%% file: main.tex
\documentclass[10pt,twocolumn,letterpaper]{article}

\usepackage[pagenumbers]{paperstyle}

\input{preamble}

\definecolor{linkblue}{rgb}{0.21,0.49,0.74}
\usepackage[pagebackref,breaklinks,colorlinks,allcolors=linkblue]{hyperref}

\title{HighVisc-GS: Physics-Aware Simulation of Highly Viscous Materials \\with 3D Gaussian Splatting}

\author{Yidan Fan$^{1}$ \qquad Yihan Cao$^{1}$ \qquad Renjiao Yi$^{1}$ \qquad Kai Xu$^{2}$ \qquad Chenyang Zhu$^{1}$\\[4pt]
$^{1}$National University of Defense Technology \qquad $^{2}$Chinese Academy of Sciences\\[4pt]
Project page: \url{https://highvisc-gs.github.io/}}

\begin{document}
\maketitle
\input{sec/0_abstract}

\input{figures/teaser}
\input{sec/1_intro}
\begin{figure*}[t]
  \centering
  \includegraphics[width=\textwidth]{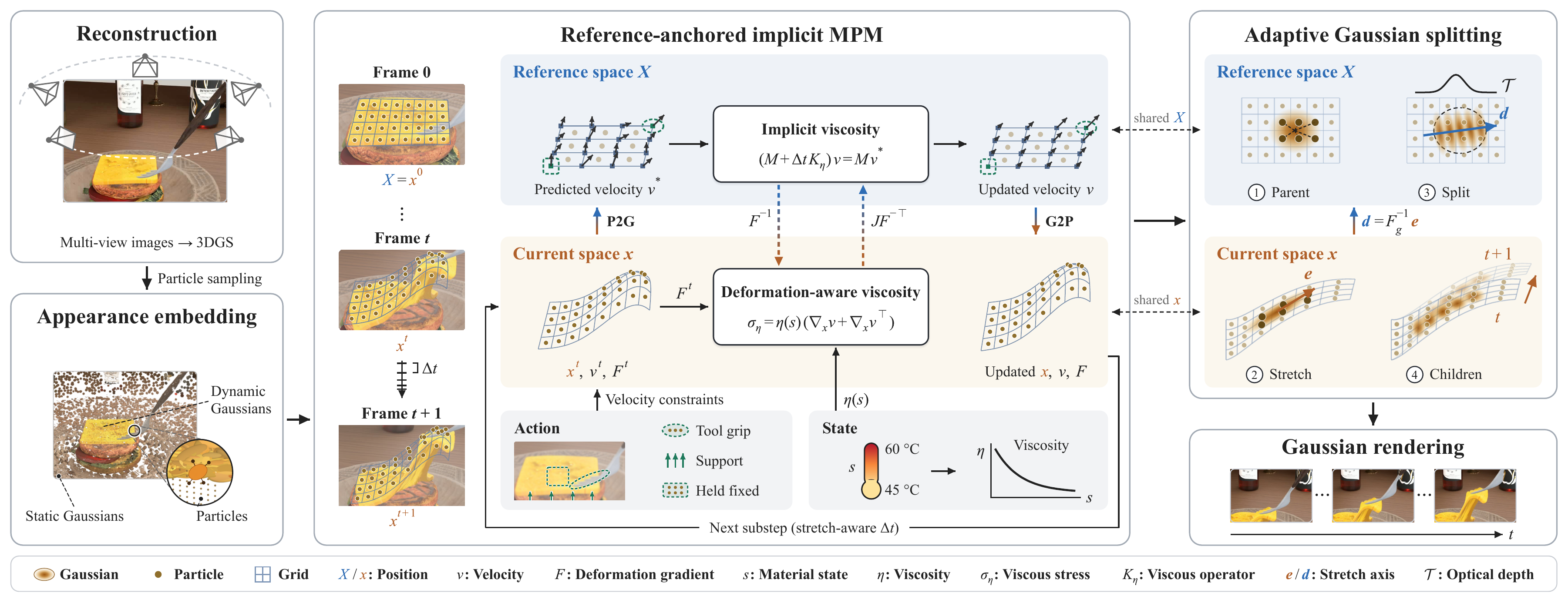}
  \caption{\textbf{Overview of \method.}
Left: Multi-view reconstruction produces a 3DGS asset, from which volumetric particles are sampled for simulation.
Middle: Our reference-anchored implicit MPM solver uses fixed-reference transfers and deformation-gradient mapping to compute viscous stresses from the current deformation. State-dependent rheology and action-driven velocity constraints govern material dynamics, while implicit integration and stretch-aware time stepping maintain numerical stability.
Right: Adaptive Gaussian splitting places child Gaussians in the shared reference configuration by mapping back the deformed major-axis direction. The children then follow MPM-driven deformation through particle associations, while optical-depth redistribution preserves visual continuity.}
  \label{fig:pipeline}
\end{figure*}
\input{sec/2_related}
\input{sec/3_method}
\input{sec/4_experiments}
\input{sec/5_conclusion}

{
    \small
    \bibliographystyle{ieeenat_fullname}
    \bibliography{references}
}

\end{document}

%% file: preamble.tex
\usepackage{microtype}

\usepackage{cuted}
\usepackage{caption}
\usepackage{amsmath,amssymb}
\usepackage{graphicx}
\usepackage{booktabs}
\usepackage{multirow}
\usepackage{xspace}
\usepackage{xcolor}
\newcommand{\method}{HighVisc-GS\xspace}
\newcommand{\F}{\mathbf{F}}

\usepackage{pifont}

%% file: sec/0_abstract.tex
\begin{abstract}
3D Gaussian Splatting (3DGS) is moving from static reconstruction toward interactive physical simulation, yet visually realistic results are not physically correct.
This gap is particularly evident for high-viscosity materials such as honey and dough, which are common in daily life and industry.
Their flow and large deformation under external actions, together with state-dependent material properties, make accurate dynamic prediction challenging for existing methods.
To this end, we present \method, a physics-aware 3DGS framework for high-viscosity materials.
At its core, a shared reference configuration unifies physical simulation and Gaussian appearance updates.
For physical simulation, a reference-anchored implicit material point method (MPM) solver preserves material connectivity under large deformation, supporting stable and accurate dynamic prediction across actions and physical states.
For Gaussian appearance, adaptive splitting in the same reference configuration creates particle-driven rendering primitives, maintaining visual continuity during deformation.
Quantitative physical verification shows that our simulations agree with analytical references and outperform existing Gaussian simulation methods.
Using independently measured material properties, \method also closely follows measured fluid spreading in a real-world experiment.
\end{abstract}

%% file: figures/teaser.tex
\begin{figure}[t]
  \centering
  \includegraphics[width=\linewidth]{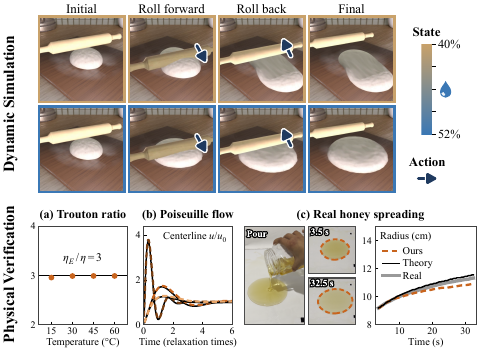}
  \caption{\textbf{State-dependent dynamic simulation.}
Under the same rolling action, \method produces distinct dough deformations across material states.
\textbf{Physical verification.}
Our simulations match analytical solutions for both (a) viscous stresses (\mbox{Trouton's} law) and (b) fluid motion.
(c) Using independently measured material properties, we further validate simulated honey spreading against real-world measurements, alongside theoretical predictions.
}
  \label{fig:teaser}
\end{figure}

%% file: sec/1_intro.tex
\section{Introduction}
\label{sec:intro}

Predicting how a real object responds to an action is fundamental to digital twins, robotic manipulation, and world models~\cite{jiang2025phystwin,jiang2024vrgs,yu2026physicsawaresurvey,yang2025physworld}.
While 3D reconstruction can recover the photorealistic appearance of real objects~\cite{kerbl2023gaussians}, the resulting representations remain static.
Two lines of work have therefore emerged to endow these reconstructions with interactive dynamics: physics-aware 3DGS~\cite{yu2026physicsawaresurvey} and hybrid generative simulation~\cite{li2025wonderplay}.
The former couples 3DGS with physics solvers~\cite{sulsky1994mpm,provot1995massspring}: Gaussians represent the reconstructed appearance, while the solver computes deformations that are transferred to the Gaussians~\cite{xie2024physgaussian,zhang2024physdreamer,jiang2025phystwin,lin2025omniphysgs,huang2026gaussianfluent,yang2026megas}.
The latter combines physics simulation with video generation to animate reconstructed scenes: given a sequence of actions, a physics engine predicts coarse motion, which a video generation model or a neural network then refines along with the visual appearance~\cite{zhan2026perpetualwonder,li2025wonderplay,li2026deformmaster,kim2026physvideo,huang2026fluidgenzero}.

Although both lines of work produce visually convincing simulations, appearance alone cannot establish physical correctness~\cite{dumebi2026gaussianbench}.
Many physics-aware 3DGS methods are evaluated primarily through visual inspection or photometric metrics such as PSNR~\cite{yu2026physicsawaresurvey}.
Hybrid generative simulators refine simulated motion using video generation models~\cite{zhan2026perpetualwonder,li2025wonderplay}, which may reproduce motion patterns without capturing the underlying mechanics~\cite{liu2026interactivesurvey}.
The resulting simulations are likewise evaluated mainly through video-level metrics and user studies~\cite{zhan2026perpetualwonder,kim2026physvideo}.

High-viscosity materials such as honey and dough are common in the real world~\cite{shi2023robocook,xian2023fluidlab}, yet their state-dependent flow and deformation make the gap between appearance and physical correctness particularly evident. For example, honey's viscosity changes markedly with temperature~\cite{yanniotis2006honey}: under the same lifting motion, cold honey forms a thick column that drains slowly, whereas warm honey draws a thin thread that drains quickly. Accurately predicting these responses requires modeling how material properties vary with physical state and govern the resulting dynamics.
Hybrid generative simulators rely on video models that may produce physically inconsistent predictions when physical parameters fall outside the training distribution~\cite{kang2025howfar}.
In contrast, physics-aware 3DGS methods explicitly parameterize material properties, providing a basis for modeling state-dependent dynamics~\cite{xie2024physgaussian,zhang2024physdreamer,lin2025omniphysgs,huang2026gaussianfluent,yang2026megas}.
However, these methods face three challenges when applied to high-viscosity materials.
First, explicit viscous integration requires many substeps for numerical stability at high viscosities~\cite{batty2008viscous}, while large deformation can cause numerical fracture in conventional MPM~\cite{devaucorbeil2020tlmpm,su2021aulmpm}.
Second, many existing methods either keep material parameters fixed or switch discretely between constitutive models~\cite{yang2026megas}, whereas material properties often vary continuously with physical conditions such as temperature. 
Finally, sustained stretching can excessively elongate Gaussians, causing rendering artifacts such as spikes~\cite{xie2024physgaussian} and apparent discontinuities.

To this end, we present \method, a physics-aware 3DGS framework for high-viscosity materials that predicts their dynamic responses to actions across physical states.
At its core, a shared reference configuration unifies physical simulation and Gaussian appearance updates.
For physical simulation, we develop a reference-anchored implicit MPM solver.
By fixing particle-to-grid neighborhoods in the reference configuration, the solver preserves material connectivity under sustained stretching.
To accurately compute viscous stresses under these fixed-reference transfers, we account for the current deformation through deformation-gradient mapping.
Implicit viscous integration improves numerical stability and computational efficiency at high viscosities, while stretch-aware time stepping maintains the stability of the remaining explicit updates.
Building on this stable solver, we incorporate physically based, state-dependent rheological models~\cite{yanniotis2006honey,castro1982mold,meerts2017water} to capture how material properties vary continuously with physical state.
For Gaussian appearance, we adaptively split elongated Gaussians in the same reference configuration, allowing the children to follow material deformation through particle-driven updates, while optical-depth redistribution preserves visual continuity.

In summary, our contributions are:
\begin{itemize}
\item \textbf{Shared reference configuration.} We unify physical simulation and Gaussian appearance updates in a shared reference configuration, using deformation-gradient mappings to maintain consistency with the evolving material deformation.
\item \textbf{High-viscosity physical simulation.} We develop a reference-anchored implicit MPM solver with continuous state-dependent rheology for stable and accurate prediction of material dynamics across actions and states.
\item \textbf{Adaptive Gaussian splitting.} We introduce adaptive Gaussian splitting in the same reference configuration to create particle-driven rendering primitives, with optical-depth redistribution to maintain visual continuity.
\item \textbf{Quantitative physical verification.} We establish quantitative evidence for physically faithful, state-dependent dynamics through analytical verification, refinement tests, and real-world validation (Fig.~\ref{fig:teaser}).
\end{itemize}

%% file: sec/2_related.tex
\section{Related work}
\label{sec:related}

\paragraph{Interactive dynamics for reconstructed objects.}
Physics-aware 3DGS endows reconstructed objects with interactive dynamics by coupling Gaussians with physics solvers, allowing physical models to drive object motion. PhysGaussian~\cite{xie2024physgaussian} pioneered the integration of MPM and 3DGS for simulating a range of materials.
GaussianFluent~\cite{huang2026gaussianfluent} addresses brittle fracture, while VersaGauss~\cite{su2026versagauss} simulates multiphase interactions with inviscid fluids.
MeGAS~\cite{yang2026megas} uses a melting threshold to switch discretely between elastic and viscoplastic constitutive models.
More recently, i-PhysGaussian~\cite{cao2026iphysgaussian} integrates MPM implicitly with Newton--GMRES to permit large time steps for stiff materials.
We address a different regime, viscosity-dominated materials under sustained stretching, by fixing the transfers in the reference configuration and integrating viscous forces implicitly through deformation-gradient mapping, which supports continuous state-dependent rheology.
Such sustained deformation can also severely elongate Gaussians, leading to rendering artifacts. 
While existing methods constrain Gaussian anisotropy or covariance to mitigate this issue~\cite{xie2024physgaussian,gao2024meshgs,pig2025multimaterial,hyung2024erank,su2026versagauss}, we adaptively split Gaussians in the reference configuration shared with our solver and redistribute their optical depth to preserve visual continuity.

\paragraph{Physical modeling of viscous materials.}
Implicit viscosity solvers have been developed for grid-based~\cite{batty2008viscous,larionov2017variational}, SPH~\cite{weiler2018viscosity}, and MPM~\cite{fang2019sillyrubber,su2021viscoelastic} methods to relax time-step restrictions.
Such solvers can be verified against analytical rheological relations, such as the Trouton ratio for Newtonian fluids, and validated against experimental measurements~\cite{trouton1906,mckinley2002fiser}.
Meanwhile, conventional MPM can suffer from cell-crossing noise and numerical fracture under large deformation.
Total-Lagrangian MPM~\cite{devaucorbeil2020tlmpm,devaucorbeil2020review} mitigates these issues through fixed reference-space particle--grid transfers, while A-ULMPM~\cite{su2021aulmpm} adaptively updates the reference configuration.
Fixed reference-space transfers alone, however, do not account for the current deformation when computing viscous stresses.
We therefore derive a deformation-aware implicit viscous operator on the reference grid using deformation-gradient mapping.
Combined with continuous state-dependent rheology, this solver enables physically faithful prediction of high-viscosity material dynamics across physical states.

%% file: sec/3_method.tex
\section{Method}
\label{sec:method}

Given a 3DGS asset reconstructed from multi-view images, an external action, and a material condition, \method predicts physically faithful material dynamics using a shared reference configuration and outputs a sequence of deforming Gaussians for rendering from arbitrary viewpoints (Fig.~\ref{fig:pipeline}).
\subsection{Representation and simulation overview}
\label{sec:representation}

\noindent\textbf{Particles and Gaussians.} Reconstructed Gaussians are concentrated on the object surface and vary in sampling density and scale.
Using them directly as simulation primitives would lead to a surface-biased mass distribution and uneven volume discretization.
We therefore estimate the material volume from the reconstructed asset and uniformly sample particles $p$ within it for physical simulation, while retaining surface Gaussians $g$ for rendering.
Each Gaussian $g$ is associated with its $K$ nearest particles in the initial reference configuration, denoted collectively by $\mathcal{P}_g$.

\noindent\textbf{Simulation loop.} We simulate particle dynamics using the material point method (MPM) on a fixed reference grid through successive substeps involving particle-to-grid (P2G) and grid-to-particle (G2P) transfers.
At each substep, state-dependent rheological laws determine particle material properties (Sec.~\ref{sec:rheology}), while external actions and boundary conditions constrain particle velocities before P2G (Sec.~\ref{sec:action}).
Particle mass and momentum are then transferred to the reference grid through P2G.
Viscous forces are integrated implicitly on the grid, with viscous stresses computed from velocity gradients mapped to the current configuration (Sec.~\ref{sec:method:solver}).
The resulting grid velocities are transferred back to the particles through G2P, updating their positions and deformation gradients.
The surface Gaussians then follow particle deformation through fixed associations and are adaptively split in the reference configuration for dynamic rendering (Sec.~\ref{sec:appearance}).

\subsection{Reference-anchored implicit MPM solver}
\label{sec:method:solver}

\noindent\textbf{Fixed-reference transfer.}
In conventional MPM, particle--grid interpolation weights are determined by the current particle positions $\mathbf{x}_p$.
Under sustained stretching, neighboring particles may lose their shared grid nodes, leading to numerical fracture.
To maintain particle coupling, we instead compute the interpolation weights in the reference configuration~\cite{devaucorbeil2020tlmpm,su2021aulmpm} and keep them fixed throughout the simulation.
Specifically, the weights are computed from the initial positions $\mathbf{X}_p$ and $\mathbf{X}_i$ of particle $p$ and grid node $i$, respectively, as $N_{ip}=N(\mathbf{X}_p-\mathbf{X}_i)$.

\noindent\textbf{Implicit viscosity.}
The Cauchy stress $\boldsymbol{\sigma}=-p\mathbf{I}+\boldsymbol{\sigma}_\eta+\boldsymbol{\sigma}_e$ comprises pressure $p$, viscous stress $\boldsymbol{\sigma}_\eta=\eta(\nabla_{\mathbf{x}}\mathbf{v}+\nabla_{\mathbf{x}}\mathbf{v}^\top)$, and elastic stress $\boldsymbol{\sigma}_e$, including Oldroyd-B and Gent terms.
At high viscosities, explicit integration of the viscous term requires small time steps for numerical stability~\cite{batty2008viscous}.
We therefore introduce an implicit viscous solver on the fixed reference grid.
However, viscous stresses depend on velocity gradients in the current configuration, whereas our particle--grid interpolation is anchored to the reference configuration.
We bridge the two configurations using the particle deformation gradient $\mathbf{F}_p$:
\begin{equation}
    \nabla_{\mathbf{x}}\mathbf{v}
    =
    \nabla_{\mathbf{X}}\mathbf{v}\,\mathbf{F}_p^{-1}.
    \label{eq:grad_map}
\end{equation}
The resulting viscous stresses are mapped back to the reference configuration using $\mathbf{F}_p^{-\top}$ and the volume ratio $J_p=\det\mathbf{F}_p$, yielding a deformation-aware implicit viscous operator $\mathbf{K}_\eta$.
The velocity update is then obtained by solving $(\mathbf{M}+\Delta t\,\mathbf{K}_\eta)\mathbf{v}=\mathbf{M}\mathbf{v}^{*}$ using preconditioned conjugate gradients, where $\mathbf{M}$ is the lumped grid mass matrix and $\mathbf{v}^{*}$ denotes the predicted grid velocities before viscous integration.
This symmetric positive definite system removes the explicit viscous stability restriction, and the update does not increase kinetic energy.

\noindent\textbf{Stretch-aware time stepping.}
The remaining terms, $p$ and $\boldsymbol{\sigma}_e$, are still integrated explicitly and must satisfy the Courant--Friedrichs--Lewy (CFL) condition, which limits the time step according to the grid spacing and physical propagation speed~\cite{courant1967partial}.
Under large deformation, however, the fixed reference-grid spacing no longer reflects the material's current local length scales.
We therefore use the minimum singular value $\sigma_{\min}$ of the particle deformation gradient $\mathbf{F}_p$ to estimate deformed length scales and adapt the time step:
\begin{equation}
    \Delta t
    = C_{\mathrm{CFL}}
    \frac{\Delta x\,\hat{\sigma}_{\min}}
    {c_{\max}},
\end{equation}
where $\hat{\sigma}_{\min}$ is a low quantile of $\sigma_{\min}(\mathbf{F}_p)$ over particles, $\Delta x$ is the reference-grid spacing, $c_{\max}$ is the maximum characteristic wave speed, and $C_{\mathrm{CFL}}$ is a safety factor.

\subsection{State-dependent rheology}
\label{sec:rheology}

The reference-anchored implicit MPM solver provides a stable framework for computing material dynamics, while the resulting motion also depends on constitutive parameters such as viscosity $\eta$, elastic modulus $G$, and relaxation time $\tau$.
Existing physics-aware 3DGS methods have incorporated material states, as exemplified by MeGAS~\cite{yang2026megas}, which switches between constitutive models at a predefined temperature threshold.
However, the rheological properties of real materials often vary continuously with material state: the viscosity of honey changes with temperature, while that of dough depends on water content.
Such state changes can alter viscosity by several orders of magnitude, making explicit viscous integration increasingly restrictive.

Building on the stability of our implicit solver, we incorporate continuous state-dependent rheological laws to model these variations.
Specifically, we represent the material state as $s(\mathbf{x},t)$ and determine the constitutive parameters of each particle as $\theta(s)=\theta_{\mathrm{ref}}f_\theta(s)$ for $\theta\in\{\eta,G,\tau\}$.
Here, $\theta_{\mathrm{ref}}$ denotes the parameter value at a reference state, and $f_\theta(s)$ describes how the parameter varies with temperature, degree of cure, or water content~\cite{yanniotis2006honey,castro1982mold,meerts2017water}.

\subsection{Actions and boundary conditions}
\label{sec:action}

Materials may flow or deform under body forces such as gravity or in response to external actions such as stretching, stirring, and rolling.
While body forces enter the dynamics directly, contact with tools and supports generally depends on the current positions of the deforming material and the boundaries.
Our MPM solver performs particle--grid transfers on a fixed reference grid and thus cannot directly capture these evolving contact relationships.
To incorporate boundary interactions into the reference-grid simulation, we impose particle velocity constraints before each P2G transfer, so that their effects are reflected in the subsequent grid momentum update and the implicit viscous solve.
We consider two types of boundary interaction: sliding contact, which permits relative motion between the material and the boundary, and fixed attachment, which prevents it.

For sliding contact, we detect contacting particles in the current configuration and prevent penetration by removing their inward relative velocity in the normal direction, while allowing relative motion along the boundary.
For high-viscosity materials, however, a thin viscous layer may form near moving tools, whose unresolved velocity profile affects how strongly the tool entrains the material.
We therefore employ a Navier-slip condition to regulate the tangential relative motion between the material and the tool:
\begin{equation}
    \mathbf{v}_{p,\parallel}
    \leftarrow
    \mathbf{v}_{b,\parallel}
    +
    (\mathbf{v}_{p,\parallel}-\mathbf{v}_{b,\parallel})
    \exp\left(-\frac{\eta\Delta t}{\rho\ell_s\delta}\right),
\end{equation}
where $\mathbf{v}_{p,\parallel}$ and $\mathbf{v}_{b,\parallel}$ denote the particle and boundary tangential velocities, $\eta$ and $\rho$ are the material viscosity and density, and $\ell_s$ and $\delta$ are the slip length and layer thickness.

For fixed attachments, such as grasped ends during stretching, we identify attached particles in the reference configuration and constrain their velocities to match the boundary motion.
The corresponding Dirichlet conditions are also imposed on reference-grid nodes during the implicit solve, maintaining attachment under large deformation.

\subsection{Gaussian appearance with adaptive splitting}
\label{sec:appearance}
Using the particle--Gaussian associations established in Sec.~\ref{sec:representation}, the current position and local deformation gradient of each Gaussian $g$ are computed from its neighboring particles $\mathcal{P}_g$ in the reference configuration:
\begin{equation}
\begin{aligned}
    \mathbf{x}_g
    &= \sum_{p\in\mathcal{P}_g}
    \phi_{gp}
    \left(\mathbf{x}_p+\mathbf{F}_p(\mathbf{X}_g-\mathbf{X}_p)\right),\\
    \mathbf{F}_g
    &= \sum_{p\in\mathcal{P}_g}\phi_{gp}\mathbf{F}_p,
\end{aligned}
\end{equation}
where $\phi_{gp}$ denotes the normalized inverse-distance weight computed in the reference configuration.
The Gaussian covariance is updated as $\boldsymbol{\Sigma}_g=\mathbf{F}_g\boldsymbol{\Sigma}_{g,0}\mathbf{F}_g^\top$~\cite{xie2024physgaussian}.

However, under large stretching, Gaussian kernels can become excessively elongated while their peak opacity remains unchanged, producing beading or apparent discontinuities when rendering thin threads or films. To address these artifacts, we split elongated Gaussians in the reference configuration and adapt the number of children to the degree of stretch.
Specifically, we map the major-axis direction $\mathbf e$ of the deformed parent Gaussian back to the reference configuration via $\mathbf d=\mathbf F_g^{-1}\mathbf e$, and place the child Gaussians along $\mathbf d$ at reference positions $\mathbf X_g^{(k)}=\mathbf X_g+u^{(k)}\mathbf d$.
Each child then becomes a new rendering primitive associated with nearby particles in the reference configuration, following the material motion and deformation through the same particle-driven updates as the original Gaussians.

We further redistribute the parent Gaussian's optical depth among the children using a Gaussian envelope:
\begin{equation}
    \mathcal{T}_g^{(k)}
    \propto
    \exp\left(
    -\frac{(u^{(k)})^2}{2(L^2-L_c^2)}
    \right),
    \;\;
    \textstyle\sum_k \mathcal{T}_g^{(k)}L_c=\mathcal{T}_gL,
\end{equation}
where $u^{(k)}=k\,\Delta u$ ($k=-m,\ldots,m$) denotes the child offset with spacing $\Delta u$, $L$ and $L_c$ are the major-axis standard deviations of the deformed parent and child Gaussians, and $\mathcal{T}_g$ and $\mathcal{T}_g^{(k)}$ are their optical depths.
The Gaussian envelope preserves the parent's spatial distribution along the major axis, while normalization conserves the integrated optical depth, reducing rendering artifacts under large deformation.

%% file: sec/4_experiments.tex
\section{Experiments}
\label{sec:exp}

\noindent\textbf{Implementation details.}
We evaluate HighVisc-GS on five high-viscosity materials: honey, resin, dough, cheese, and wax.
Each scene is reconstructed with 3DGS from multi-view images, with volumetric particles initialized from the reconstructed geometry.
The scenarios include gravity-driven flow and tool actions such as lifting, stirring, stretching, rolling, and stamping, across material states varying in temperature, water content, or degree of cure.
Unless otherwise noted, runtimes are measured on an RTX 4090 GPU.

\begin{figure}[t]
  \centering
  \includegraphics[width=\linewidth]{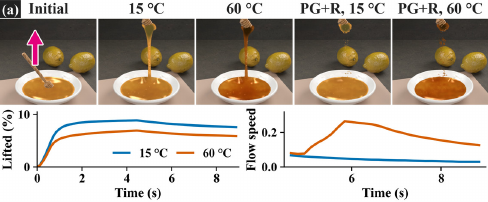}\par\vspace{3pt}
  \includegraphics[width=\linewidth]{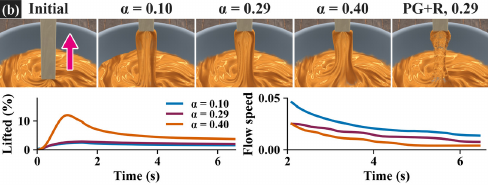}\par\vspace{3pt}
  \includegraphics[width=\linewidth]{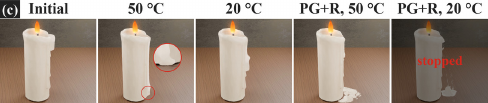}
  \caption{\textbf{Responses across material states.}
  (a) Honey filaments at different temperatures.
  (b) Resin lifting at different degrees of cure $\alpha$.
  (c) Candle flow at different temperatures; the inset shows wax reaching the table. 
  PG+R combines the official PhysGaussian solver with our renderer. 
  Lifted denotes the fraction of material above its initial surface.
  Flow speed is measured after tool motion stops.
  The PG+R candle simulation at 20\,$^\circ$C stops at 0.72\,s.}
  \label{fig:state}
\end{figure}

\noindent\textbf{Baselines.}
We compare HighVisc-GS with two representative physics-aware Gaussian simulation methods, PhysGaussian~\cite{xie2024physgaussian} (PG) and MeGAS~\cite{yang2026megas}.
All methods use matched scene, action, and camera settings, retaining their original solvers with material parameters matched where supported.

\subsection{State-dependent dynamics}
\label{sec:exp:state}

\noindent\textbf{State-dependent responses.}
For the same asset and action, different material states produce distinct dynamic responses.
As shown in Fig.~\ref{fig:state}, honey forms different threads at 15 and 60\,$^\circ$C.
At $t=6.0$\,s, after the spoon stops, the 99th-percentile material speed is approximately 0.26 scene units/s at 60\,$^\circ$C versus 0.046 at 15\,$^\circ$C.
For resin, increasing the degree of cure from 0.10 to 0.40 raises the peak lifted fraction from 2.47\% to 12.0\%.
For the candle, 5.9\% of the wax reaches the table at 50\,$^\circ$C versus none at 20\,$^\circ$C over the same duration.
In contrast, PhysGaussian breaks the honey thread and lets the lifted resin fall back to nearly its initial height.

\begin{figure}[t]
  \centering
  \includegraphics[width=\linewidth]{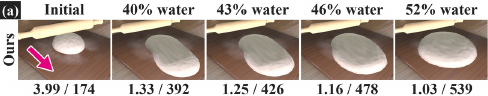}\par\vspace{3pt}
  \includegraphics[width=\linewidth]{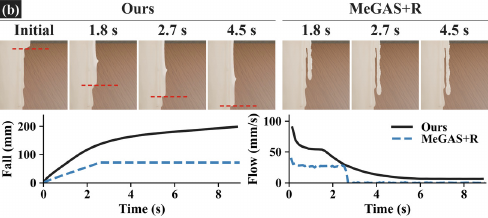}
  \caption{\textbf{Continuous state-dependent responses.}
  (a) Dough rolling at different initial water contents. Values below each image indicate thickness (cm) / footprint area (cm$^2$).
  (b) A candle cooling from 50 to 20\,$^\circ$C; red dashes mark our wax front.
  MeGAS+R combines the official MeGAS solver with our renderer.
  Fall is the mean downward displacement of the wax, and Flow is its rate.
  }
  \label{fig:continuous}
\end{figure}

\noindent\textbf{Continuous state-dependent responses.}
\method captures continuous changes in material response through state-dependent rheological laws.
Increasing dough water content from 40\% to 52\% reduces its post-rolling thickness from 1.33 to 1.03\,cm and increases its footprint area from 392 to 539\,cm$^2$, with gradual changes at intermediate states (Fig.~\ref{fig:continuous}(a)).
This continuous dependence also holds as material states evolve over time.
In Fig.~\ref{fig:continuous}(b), the candle cools from 50 to 20\,$^\circ$C.
MeGAS abruptly switches from a liquid to a solid constitutive model, after which the wax nearly stops flowing.
In contrast, \method continuously updates the rheological parameters with temperature, allowing the wax to slow gradually.

\begin{figure}[t]
  \centering
    \includegraphics[width=\linewidth]{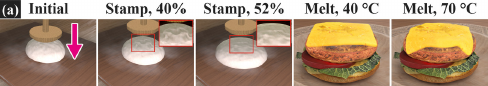}\par\vspace{3pt}
  \includegraphics[width=\linewidth]{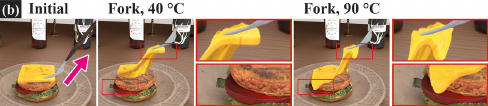}
  \caption{\textbf{Material responses under different actions.}
  (a) Dough stamping and cheese melting under gravity.
  (b) Cheese lifted by a fork.
  Percentages on the dough images indicate water content.
  Contrast is stretched in the magnified stamping view.
  The 90\,$^\circ$C parameters are extrapolated from the 70\,$^\circ$C state.}
  \label{fig:action}
\end{figure}

\noindent\textbf{Responses under different actions.}
Material response depends on both physical state and external action.
As shown in Figs.~\ref{fig:continuous}(a) and~\ref{fig:action}(a), rolling spreads the dough, whereas stamping produces a localized imprint.
Wetter dough spreads further during rolling, while drier dough retains a deeper imprint after stamping.
Temperature also affects how cheese responds to gravity and fork lifting.
Under gravity, the cheese sags further at 70\,$^\circ$C than at 40\,$^\circ$C (Fig.~\ref{fig:action}(a)).
When lifted by a fork, it deforms into a sheet at 40\,$^\circ$C but draws into a thin thread at 90\,$^\circ$C (Fig.~\ref{fig:action}(b)).

\subsection{Physical verification}
\label{sec:exp:verify}

\begin{figure}[t]
  \centering
  \includegraphics[width=\columnwidth]{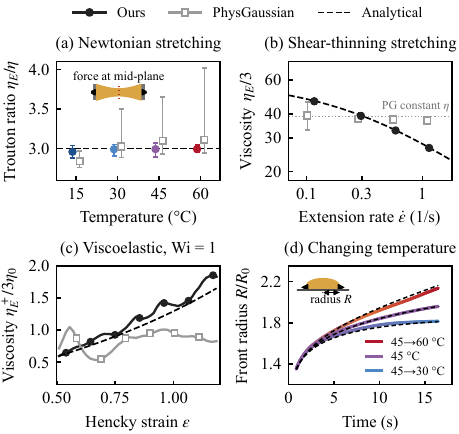}
  \caption{\textbf{Physical verification against analytical references and PhysGaussian.}
(a) Trouton ratios of honey at four temperatures; markers show the median and bars the 5--95\% range.
(b) Extensional viscosity of shear-thinning dough (Cross model) at four extension rates, compared with PhysGaussian using constant viscosity.
(c) Oldroyd-B start-up extension at $\mathrm{Wi}=1$, with transient extensional viscosity $\eta_E^+$ and zero-shear viscosity $\eta_0$.
(d) Gravity-driven spreading under evolving states.}
  \label{fig:verify}
\end{figure}

Following established verification practice~\cite{oberkampf2010verification,roy2005verification}, we assess physical accuracy against analytical references and numerical reliability through refinement tests.
To establish physical accuracy from constitutive stresses to macroscopic motion, we test Newtonian honey, shear-thinning dough (Cross model~\cite{cross1965}), and analytical Oldroyd-B~\cite{oldroyd1950} and Gent~\cite{gent1996} benchmarks, with quantitative comparisons against PhysGaussian.
We further use honey to verify physical consistency as the material state evolves during simulation, a setting not supported by PhysGaussian.
The results are summarized in Fig.~\ref{fig:verify} and Tab.~\ref{tab:physical}.

\noindent\textbf{Constitutive stress.}
We first examine extensional stresses, which play a key role in viscous filament dynamics, using filament stretching extensional rheometry (FiSER).
For Newtonian fluids, the Trouton relation predicts $\eta_E=3\eta$~\cite{trouton1906,mckinley2002fiser,yao1998filament}.
Across four temperatures spanning a 118-fold viscosity variation, our extensional viscosity errors remain within 0.2--1.3\%, compared with 0.9--5.3\% for PhysGaussian at matched viscosities (Fig.~\ref{fig:verify}(a), Tab.~\ref{tab:physical}).
Since viscosity can also depend on deformation rate, we further examine extensional stresses in shear-thinning dough using the Cross-model reference $\eta_E=3\eta_C(\sqrt{3}\dot{\epsilon})$, with Cross shear viscosity $\eta_C$ and extension rate $\dot{\epsilon}$.
Across four extension rates, our errors are 0.4--0.7\%, whereas PhysGaussian's constant-viscosity approximation yields 5.2--37.5\% (Fig.~\ref{fig:verify}(b)).
To extend verification from extension to shear, we perform Couette tests~\cite{morris1997sph}, obtaining errors of 3.2--4.3\% for Newtonian and 2.2--4.2\% for Cross fluids. Beyond purely viscous behavior, we evaluate viscoelastic stress evolution and nonlinear elasticity with finite extensibility.
In Oldroyd-B start-up extension at Weissenberg number $\mathrm{Wi}=1$, our model captures transient strain hardening, whereas PhysGaussian fails to capture it.
The extensional viscosity errors are 8.7\% for our method and 23.6\% for PhysGaussian (Fig.~\ref{fig:verify}(c)).
For Gent uniaxial extension, our tensile-force errors are 4.9\% and 4.0\% at extensibility limits $J_m=12$ and $360$, respectively, against the closed-form solution (Tab.~\ref{tab:physical}).

\noindent\textbf{Macroscopic flow.}
Accurate constitutive stresses must also translate into physically consistent material motion.
We first examine the transient flow response of an Oldroyd-B fluid through start-up Poiseuille flow, a standard benchmark for viscoelastic solvers~\cite{duarte2008startup,izbassarov2018multiphase}.
Our peak centerline velocity deviates from the analytical solution of Waters and King~\cite{waters1970unsteady} by 1.8--2.9\% across three fluids.
We then examine gravity-driven free-surface spreading, comparing the simulated front radius with Huppert's similarity solution~\cite{huppert1982}.
Across simulations at fixed temperatures between 37.5 and 60\,$^\circ$C, our maximum relative front-radius errors are 1.4--3.1\%, compared with 5.0--5.5\% for PhysGaussian (Tab.~\ref{tab:physical}).
We further compare our predictions with measurements from a real honey-spreading experiment.
Honey viscosity is measured independently using the falling-ball method~\cite{happel1965low}, and the simulation is initialized from the honey-layer thickness profile measured 3.5\,s after pouring ends.
The subsequent flow is predicted entirely by our simulator, with later video used for validation.
Over the next 29\,s, the maximum relative error between the predicted and measured spreading-front radii is 3.7\% (Fig.~\ref{fig:teaser}(c)).
These results show that \method not only agrees with analytical references but also predicts real-world material flow using independently measured material properties.

\noindent\textbf{Continuously evolving material states.}
We also verify constitutive stress accuracy and macroscopic motion as state-dependent viscosity evolves within a single simulation. In FiSER tests with continuously varying temperature, our extensional viscosity agrees with the instantaneous constitutive predictions, with errors of 0.8\% and 0.2\% during heating and cooling, respectively.
For macroscopic motion, we simulate honey spreading as its temperature increases from 45 to 60\,$^\circ$C or decreases from 45 to 30\,$^\circ$C.
We derive a fitting-free analytical reference using a time transformation of Huppert's thin-film equation.
Our simulated spreading follows the predicted acceleration during heating and deceleration during cooling, with maximum front-radius errors of 1.6\% and 1.5\%, respectively (Fig.~\ref{fig:verify}(d), Tab.~\ref{tab:physical}).
By comparison, MeGAS, kept in its liquid phase with viscosity fixed at the initial-temperature value, yields errors of 383.6\% and 75.9\% in FiSER and 3.8\% and 14.8\% in spreading during heating and cooling, respectively.

\noindent\textbf{Numerical reliability.}
To assess sensitivity to temporal discretization, we progressively reduce the time step in the FiSER test at 45\,$^\circ$C.
With our adaptive time step reduced to $\Delta t/6$, the median Trouton ratio changes by at most 1.1\% relative to the baseline, while the filament remains continuous (Tab.~\ref{tab:physical}).
In contrast, PG's filament remains continuous at its original fixed time step of $10^{-4}$\,s but separates at $5\times10^{-5}$\,s, with separation occurring at a lower strain upon further refinement to $2.5\times10^{-5}$\,s.
Refining the grid from $240^3$ to $360^3$ keeps the median Trouton-ratio error within 0.8\% for both Newtonian honey at 45\,$^\circ$C and shear-thinning dough.

\noindent\textbf{General physical and Gaussian-state consistency.}
Beyond the material-specific verification above, we use GaussianBench~\cite{dumebi2026gaussianbench} to evaluate general physical solver behavior and Gaussian-state transfer.
HighVisc-GS passes 5/6 fundamental physics tests (Tier A; it fails only in-place momentum conservation, as do all evaluated MPM-based methods, with a relative drift of $4.7\times10^{-6}$), passes the two-material coupling test (Tier B), and passes all four applicable Gaussian-state tests (Tier C), versus 2/4 for PhysGaussian.

\begin{table}[t]
\centering
\caption{\textbf{Physical verification against analytical references and PhysGaussian (PG).} Reported errors are relative to the listed references, except for Numerics, which reports the change in Trouton ratio under time-step refinement. N/S: unsupported material behavior; separated: the filament breaks. $^\dagger$Huppert's solution with a time transformation for evolving viscosity.}
\label{tab:physical}
\small
\setlength{\tabcolsep}{2.5pt}
\renewcommand{\arraystretch}{1.08}
\resizebox{\linewidth}{!}{%
\begin{tabular}{llllcc}
\toprule
 & Test & Condition & Reference & PG & Ours \\
\midrule
\multirow{6}{*}{Stress} & FiSER & 15--60\,$^\circ$C & Trouton~\cite{trouton1906} & 0.9--5.3\% & \textbf{0.2--1.3\%} \\
 & FiSER, Cross & 4 rates & Cross~\cite{cross1965} & 5.2--37.5\% & \textbf{0.4--0.7\%} \\
 & Couette & 3 viscosities & Newtonian & 2.7--4.7\% & 3.2--4.3\% \\
 & Couette, Cross & 4 rates & Cross~\cite{cross1965} & 17.3--91.2\% & \textbf{2.2--4.2\%} \\
\cmidrule(l){2-6}
 & Start-up ext. & $\mathrm{Wi}$ 1.0\,/\,0.3 & Oldroyd-B~\cite{oldroyd1950} & 23.6\%\,/\,27.2\% & \textbf{8.7\%\,/\,5.9\%} \\
 & Gent uniaxial & $J_m$ 12\,/\,360 & Gent~\cite{gent1996} & N/S & 4.9\%\,/\,4.0\% \\
\midrule
\multirow{2}{*}{Flow} & Poiseuille & 3 fluids & Waters--King~\cite{waters1970unsteady} & 24--130\% & \textbf{1.8--2.9\%} \\
 & Spreading & 45--60\,/\,37.5\,$^\circ$C & Huppert~\cite{huppert1982} & 5.2\%\,/\,5.5\% & \textbf{2.6\%\,/\,3.1\%} \\
\midrule
\multirow{2}{*}{State} & FiSER & 30$\leftrightarrows$60\,$^\circ$C & $\eta_E=3\eta(s(t))$ & N/S & 0.8\%\,/\,0.2\% \\
 & Spreading & 45$\to$60\,/\,30\,$^\circ$C & Huppert$^\dagger$ & N/S & 1.6\%\,/\,1.5\% \\
\midrule
Numerics & FiSER & 45\,$^\circ$C, $\Delta t/6$ & $\Delta$Tr & separated & \textbf{1.1\%} \\
\bottomrule
\end{tabular}}
\end{table}

\subsection{Ablations}
\label{sec:exp:ablation}

\begin{figure}[t]
  \centering
  \includegraphics[width=\linewidth]{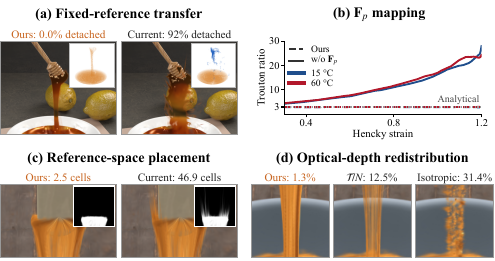}
  \caption{\textbf{Ablations.}
(a) Fixed-reference versus current-con\-fig\-u\-ra\-tion transfer in honey lifting. Insets show particles (detached in blue); percentages give the detached fraction of lifted honey.
(b) FiSER Trouton ratios with and without deformation-gradient mapping by $\mathbf{F}_p$.
(c) Reference-space versus current-con\-fig\-u\-ra\-tion child placement in stretched resin. Insets show opacity; numbers give the maximum child-to-material distance.
(d) Optical-depth redistribution versus equal allocation ($\mathcal{T}/N$ for $N$ children) and isotropic scaling. Percentages indicate the fraction of the filament centerline with opacity below 0.5.
}
  \label{fig:ablation}
\end{figure}

To evaluate the key designs of \method, we ablate the physics solver and the Gaussian appearance update built on the shared reference configuration. Main results are shown in Fig.~\ref{fig:ablation} and Tab.~\ref{tab:ablation}.

\subsubsection{Physics solver ablations}

\noindent\textbf{Reference-anchored physical computation.}
Accurate reference-anchored simulation requires both persistent material connectivity and a viscous operator that accounts for the current deformation.
Replacing only the fixed-reference transfer with conventional current-configuration transfer separates the honey filament at both 15\,$^\circ$C and 60\,$^\circ$C.
At 60\,$^\circ$C, 92\% of the lifted honey detaches from the main body, compared with 0.0\% for our method (Fig.~\ref{fig:ablation}(a), Tab.~\ref{tab:ablation}).
Connectivity alone, however, does not ensure accurate viscous stresses, as reference-space velocity gradients do not directly represent the current deformation rate. 
We then remove the deformation-gradient mapping, both $\mathbf{F}_p^{-1}$ in Eq.~\eqref{eq:grad_map} and the $\mathbf{F}_p^{-\top}$ pull-back of the viscous stress, with all other settings unchanged.
This increases the FiSER Trouton ratio from 2.96 to 12.05 at 15\,$^\circ$C and from 2.99 to 12.97 at 60\,$^\circ$C, far above the theoretical value of 3 (Fig.~\ref{fig:ablation}(b)).

\noindent\textbf{Numerical stability.}
\label{sec:exp:runtime}
Explicit integration of highly viscous forces requires small time steps for numerical stability.
In a filament-stretching test at 100\,Pa$\cdot$s, explicit integration completes the simulation only after the reference time step $\Delta t_0$ is reduced to $\Delta t_0/8$, whereas our implicit solver remains stable at $8\Delta t_0$, achieving an 11.5$\times$ speedup at the respective fastest stable settings. At 300\,Pa$\cdot$s, explicit integration fails at all tested time steps, while our method completes the simulation.
In the 60\,$^\circ$C honey scene, the explicit solver also becomes unstable at frame 28 (Tab.~\ref{tab:ablation}).
Implicit viscosity alone, however, does not ensure stability under large stretching, because the material's local length scales can become much smaller than the fixed reference-grid spacing, making conventional time-step estimates too large for the remaining explicit terms. We then remove stretch-aware time stepping with all other settings unchanged.
This causes the 60\,$^\circ$C honey simulation to fail at frame 16, whereas the full method completes all 300 frames (Tab.~\ref{tab:ablation}).

\noindent\textbf{Boundary interactions.}
We evaluate the effects of boundary treatments on material--surface interactions.
In the candle scene, removing the Navier-slip condition increases the maximum separation between the wax and the candle body from 22.6 to 131.7\,mm.
In the cheese-melting scene (Fig.~\ref{fig:action}(a)), we replace pre-P2G velocity constraints with post-update position projection.
This reduces the 1st-percentile cheese-film thickness from 2.43 to 0.02 grid cells and increases sagging at the rim (Tab.~\ref{tab:ablation}).
Thus, the Navier-slip condition maintains material--surface coupling, and pre-P2G velocity constraints prevent nonphysical compression.

\begin{table}[t]
\centering
\caption{\textbf{Ablations of key design components.}
Each variant changes only the listed component.
Honey and FiSER tests use 60\,$^\circ$C, and the filament timing test uses 100\,Pa$\cdot$s.
Detached is the fraction of lifted honey separated from the main body.
Frames report completed frames out of 300, and Time reports wall-clock time for 300 frames at each method's fastest stable step.
Separation is the maximum distance from the wax to the candle body.
Film is the 1st-percentile cheese-film thickness.
Distance is the maximum child-Gaussian-to-material distance.
}
\label{tab:ablation}
\footnotesize
\setlength{\tabcolsep}{4pt}
\begin{tabular}{@{}l l l c c@{}}
\toprule
Design & Scene & Metric & Ours & w/o \\
\midrule
Fixed-reference transfer & Honey & Detached (\%)\,$\downarrow$ & \textbf{0.0} & 92 \\
$\F_p$ mapping & FiSER & Trouton ratio\,$\to$\,3 & \textbf{2.99} & 12.97 \\
\multirow{2}{*}{Implicit viscosity} & Honey & Frames\,$\uparrow$ & \textbf{300} & 28 \\
 & Filament & Time (s)\,$\downarrow$ & \textbf{263} & 3032 \\
Stretch-aware step & Honey & Frames\,$\uparrow$ & \textbf{300} & 16 \\
Navier-slip condition & Candle & Separation (mm)\,$\downarrow$ & \textbf{22.6} & 131.7 \\
Velocity constraints & Cheese & Film (cells)\,$\uparrow$ & \textbf{2.43} & 0.02 \\
\midrule
Ref.-space placement & Resin & Distance (cells)\,$\downarrow$ & \textbf{2.5} & 46.9 \\
\bottomrule
\end{tabular}
\end{table}

\subsubsection{Gaussian appearance ablations}

\noindent\textbf{Reference-space child placement.}
For curved filaments undergoing nonuniform deformation, placing child Gaussians directly along the major axis of the deformed parent may fail to follow the local material geometry.
We thus compare this current-configuration placement with our reference-space placement.
Under the same simulated resin state, reference-space placement reduces the maximum distance from child Gaussians to the nearest physical particles from 46.9 to 2.5 grid cells (Tab.~\ref{tab:ablation}, Fig.~\ref{fig:ablation}(c)) and silhouette spill from 1.21\% to 0.00\%.
Results show that reference-space placement keeps Gaussian updates consistent with the physical simulation.

\noindent\textbf{Optical-depth redistribution.}
Accurate geometric tracking alone does not guarantee visual consistency after Gaussian splitting.
In a volume-preserving stretch test of a single Gaussian with an initial opacity of 0.6, our Gaussian-envelope allocation achieves a relative L1 error of 0.03--0.07 against the Beer--Lambert reference over stretch factors of 4--32, compared with approximately 2.0 for retaining the original opacity and 0.9 for equal optical-depth allocation.
In the stretched-resin scene, retaining the original opacity produces 0.62\% silhouette spill.
Equal optical-depth allocation reduces spill to 0.16\%, but leaves 12.5\% of the filament centerline below the half-opacity threshold.
Isotropic scaling, as used in VersaGauss~\cite{su2026versagauss}, yields a higher fraction of 31.4\%.
Our method achieves 0.00\% silhouette spill while keeping this fraction at 1.3\% (Fig.~\ref{fig:ablation}(d)).

%% file: sec/5_conclusion.tex
\section{Conclusion}
\label{sec:conclusion}

We presented \method, a framework for physically faithful simulation of state-dependent high-viscosity materials from reconstructed Gaussian representations.
By unifying physical simulation and Gaussian appearance updates in a shared reference configuration, our method maintains physical and visual consistency under large deformation.
Verification against analytical references and validation against real fluid spreading confirm its predicted material responses, and experiments across physical states and actions show distinct state-dependent dynamics.
Extending the fixed reference-space transfers to topological changes such as pinch-off and self-contact is a natural next step.